\documentclass{article}
\usepackage{spconf}
\usepackage{amsmath,graphicx,hyperref}
\usepackage{pifont}
\usepackage{booktabs}
\usepackage{amsfonts}
\usepackage{amsmath}
\usepackage{fontawesome} 
\usepackage{wasysym} 

\title{\MakeUppercase{OSG: Training-Free Objectness, Semantics, and Geometry Fusion for Zero-Shot Referring Expression Comprehension}}

\name{Lin Zhu$^{1*}$\thanks{$^*$ Equal Contribution ~~$^\dagger$ Corresponding Author}  Junbo Wang$^{1*}$  Yuke Li$^{1 \dagger}$    Yining Zhu$^{2 \dagger}$  Binyi Bai$^{3}$  Hongsong Wang$^{4}$}

\address{$^{1}$School of Software, Northwestern Polytechnical University, Xian, China \\
$^{2}$School of Computer Science, Northwestern Polytechnical University, Xian, China\\ 
$^{3}$School of Computer Science and Engineering, Beihang University, Beijing, China \\
$^{4}$School of Computer Science and Engineering, Southeast University, Nanjing, China \\
}
\begin{document}
\ninept
\maketitle

\begin{abstract}
Referring expression comprehension aims to localize target objects in images based on natural language descriptions. 
In the zero-shot setting where no task-specific training is allowed, existing approaches often suffer from critical limitations: open-vocabulary detectors tend to generate visually salient but semantically irrelevant proposals, while vision-language models align well with semantics
yet fail to resolve spatial ambiguities. To address the issues, we
propose a training-free objectness, semantics, and geometry fusion
strategy, namely OSG, for zero-shot REC that leverages pretrained
vision-language models without any task-specific fine-tuning. Our
method first employs an open-vocabulary detector to generate candidate regions, then evaluates the relevance of each region to the
query expression using three complementary measure metrics: (1)
detection confidence indicating objectness, (2) image-text matching
scores from vision-language models, and (3) spatial plausibility
from a lightweight geometry-aware reasoning model. In addition,
we also propose a plug-and-play score fusion strategy that estimates the reliability of the scoring model through two statistics:
 \textit{discrimination deviation}, indicating the confidence of the model
in distinguishing candidate scores, and  \textit{model independence}, indicating its informational complementarity. Extensive experiments
on RefCOCO/+/g datasets show that our method outperforms prior
state-of-the-art methods by a large margin.
\end{abstract}
\vspace{-2pt}
\section{INTRODUCTION}
\label{sec:intro}
\vspace{-2pt}


As a core task in computer vision, referring expression comprehension (REC) aims to identify objects in an image described by a natural language expression \cite{c:21}. Unlike traditional object detection, REC requires fine-grained alignment between visual content and linguistic cues at the instance level, without relying on predefined categories \cite{c:01}. Fully-supervised REC methods have shown impressive accuracy \cite{c:17, c:18, c:19, c:20}, but their reliance on fine-grained region-level annotations hinders scalability and generalization across domains. As a result, zero-shot REC has gained more attention in the current industry and academic scenarios, which avoids task-specific supervision by utilizing general detection models, particularly Open-Vocabulary Detectors (OVDs) \cite{c:12, c:22, c:23, c:24}, and Vision-Language Models (VLMs) \cite{c:13, c:03} trained on large-scale datasets. These models offer strong priors in objectness and semantics, enabling visual grounding without task-level adaptation. 

\begin{figure}[!ht]
\centering
\includegraphics[width=1\linewidth]{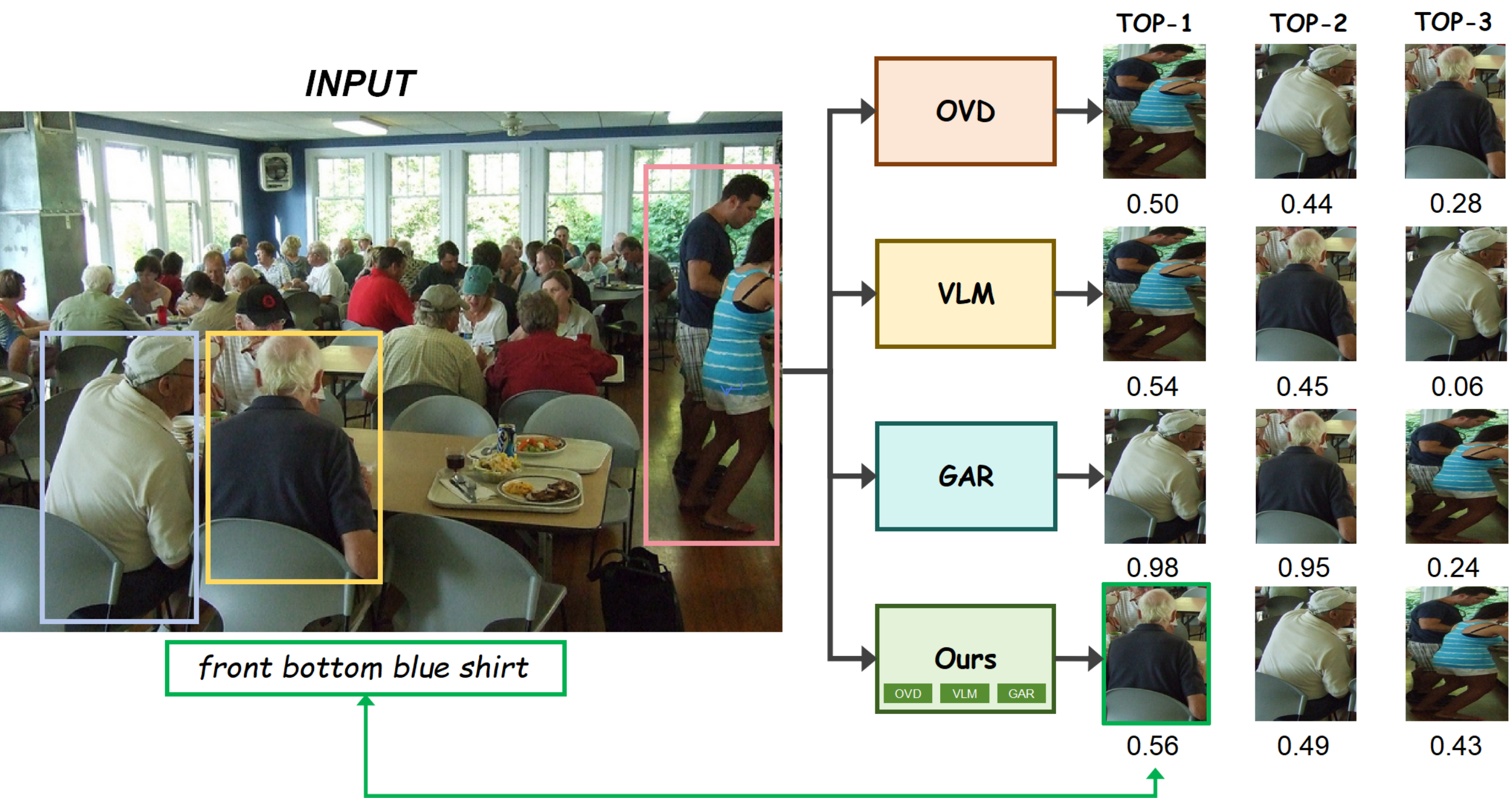}
\caption{Illustration of module disagreement and the benefit of fusion. Given the expression, OVD~\cite{c:12} proposes three regions. OVD (objectness), VLM~\cite{c:13} (semantics), and GAR (geometry) score candidates independently. The right panel shows their top-3 rankings with confidence scores. While individual modules are distracted by limited cues, our fusion accurately localizes the person in the dark blue shirt at the front.}
 \vspace{-10pt} 
\label{fig:module_conflict}
\end{figure}

Although each model offers unique strengths, existing models often fall short when applied in isolation. For example, OVDs tend to generate visually salient but semantically irrelevant proposals, while VLMs may align well with object semantics but fail to resolve spatial ambiguities, especially in complex scenes \cite{c:25}.
As shown in Figure~\ref{fig:module_conflict}, each individual model may misidentify the target due to missing semantic, contextual, or spatial cues. In contrast, their combination successfully resolves the ambiguity, illustrating the importance of objectness, semantics, and geometry fusion for accurate zero-shot REC. Given that each model evaluates candidate regions from a distinct perspective, their fusion is a natural and effective strategy.

Building on this insight, we design a training-free OSG (Objectness, Semantics, Geometry) fusion framework for zero-shot REC.
Our method first produces candidate regions via open-vocabulary detection, followed by three independent scoring models from different perspectives including objectness, semantics, and geometry.
Rather than relying on a single scoring model, our framework integrates these different scores to make a more robust and accurate decision. 
In particular, we introduce a lightweight Geometry-Aware Reasoning (GAR) model that captures spatial relations and geometric attributes expressed in language, effectively compensating for the spatial limitations of pre-trained vision-language models.

A remaining challenge is how to fuse these heterogeneous scores without any labeled data.  Simple averaging assigns equal importance to all modules regardless of their confidence or redundancy on a given dataset.  We instead introduce a plug-and-play score fusion strategy based on statistical metrics extracted from unlabeled data. Specifically, we quantify the reliability of each model by measuring (1) its \textit{discrimination deviation}, indicating the confidence of the model in distinguishing candidate scores, and (2) its \textit{model independence}, indicating its informational complementarity.

In summary, our contributions are summarized as follows: 
(1) We present a simple yet effective framework OSG that combines objectness, semantics, and geometry for zero-shot REC, including a newly proposed geometry-aware reasoning module that enhances spatial understanding; 
(2) We propose a plug-and-play score fusion strategy based on discrimination deviation and model independence, enabling adaptive fusion without supervision; 
(3) Our method achieves strong zero-shot performance on RefCOCO/+/g, delivering competitive results to prior state-of-the-art methods, while offering faster inference, particularly compared to recent approaches based on MLLMs.




\vspace{-10pt}
\section{METHODOLOGY}
\label{sec:methodology}
\vspace{-4pt}

Given an input image $I$ and a referring expression $T$, our goal is to localize the object described by $T$ in a zero-shot manner. To this end, we propose a simple yet effective strategy, namely OSG, which unifies objectness, semantic alignment, and geometric reasoning in a modular pipeline. Each module produces a candidate-level score, and OSG aggregates them via a reliability-aware fusion rule without using any annotations.

\begin{figure*}[ht]
\centering
\includegraphics[width=\linewidth]{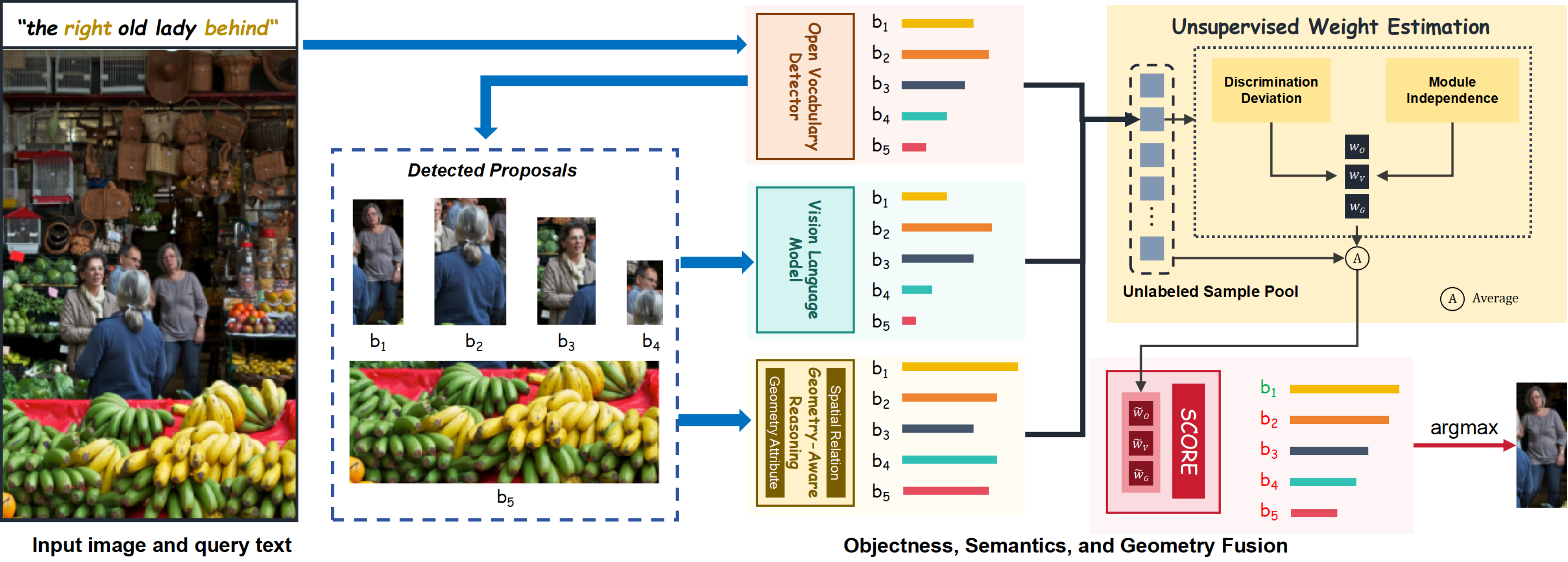}
\caption{Overview of the proposed OSG framework for zero-shot referring expression comprehension. Given an image and query text, the OVD generates region proposals $(b_1, b_2, \dots, b_K)$. Each candidate is scored by three modules: OVD (objectness), a pretrained VLM (semantic alignment), and the GAR module (spatial reasoning). The bars next to each $b_i$ indicate module-specific confidence scores. These scores are fused using unsupervised, reliability-aware weights based on discrimination deviation and module independence, yielding the final prediction. }
\label{fig:screenshot003}
 \vspace{-10pt} 
\end{figure*}

\vspace{-8pt}

\subsection{OSG Framework}

\noindent \textbf{Objectness via Open-Vocabulary Detection.} 
We first employ an OVD to extract a candidate set $\mathcal{B} = {(b_i, c_i)}_{i=1}^{K}$ from the input image $I$ and the input text $T$,  where $b_i \in \mathbb{R}^4$ denotes the $i$-th bounding box, and $c_i \in [0, 1]$ is the associated objectness confidence score. This score indicates the likelihood that $b_i$ corresponds to an object relevant to the expression $T$, and serves as the first grounding signal: $s_{\text{OVD}}(b_i) = c_i$.  These proposals define the search space for subsequent multimodal evaluation.

\noindent \textbf{Semantic via Vision-Language Models.} To model semantic compatibility, we employ a pre-trained VLM that performs binary matching between each region-text pair $(b_i, T)$. The model jointly encodes the visual content of $b_i$ and the textual expression $T$, and predicts the probability that they refer to the same entity: $s_{\text{VLM}}(b_i) = \mathbb{P}(y = 1 \mid b_i, T), \quad y \in \{0, 1\}$. This posterior probability serves as the semantic alignment score, where $y=1$ indicates a semantic match. Operating at the region-text level, the VLM provides global linguistic context and fine-grained semantic understanding.

\noindent \textbf {Geometry via Geometry-Aware Reasoning.}
While pre-trained vision–language models demonstrate strong semantic alignment capabilities, they often fail to capture explicit spatial and geometric cues expressed in natural language \cite{c:25, c:26, c:27}, such as “\textit{on the left}”, “\textit{in the middle}”, or “\textit{taller one}”. These expressions require relative spatial reasoning over candidate regions rather than holistic semantic matching. To complement vision-language scoring, We thus propose a lightweight Geometry-Aware Reasoning (GAR) module that explicitly models the spatial and geometric plausibility of candidate boxes with respect to the referring expression.
Given a candidate region $b_i$, we represent its geometry using a set of normalized descriptors: center coordinates $(x_i, y_i)$, area $a_i$, height $h_i$, and width $w_i$, all normalized by the image dimensions. 

\begin{table}[h]
\centering
\footnotesize
\begin{tabular}{l|l}
\toprule
\textbf{Cue Type} & \textbf{Associated Keywords} \\
\midrule
left    & left, west, leftmost, western \\
right   & right, east, rightmost, eastern \\
above   & above, north, top, back, behind \\
below   & below, south, under, front, underneath \\
center & center, middle \\
bigger  & bigger, largest, larger, biggest, closer, closest, close, big, large \\
smaller & smaller, smallest, tinier, tiniest, further, furthest, small, tiny, far \\
inside  & inside, within, contained\\
tall    & tall, taller, tallest, long, longer, longest \\
wide    & wide, wider, widest \\
short   & short, shorter, shortest \\
narrow  & narrow, narrower, narrowest, thin, thinner, thinnest \\
\bottomrule
\end{tabular}
\caption{Predefined cue types and their associated keywords used for geometry-aware reasoning.}
 \vspace{-15pt} 
\label{tab:cue_keywords}
\end{table}

We define a set of geometry-related cue types $\mathcal{K}$, each corresponding to a common class of spatial or geometric relations frequently observed in referring expressions as shown in Table~\ref{tab:cue_keywords}. For each cue type, we associate a curated list of keywords that captures synonymous linguistic realizations of the same underlying spatial concept (e.g., \emph{left}, \emph{leftmost}, \emph{west}). 
For a given expression $T$, we scan its text to detect the presence of keywords associated with each cue type $k \in \mathcal{K}$, and define a binary indicator $\delta_k(T) \in \{0,1\}$ that specifies whether cue $k$ is activated. For each candidate box $b_i$, we then compute a cue-specific score $f_k(b_i)\in[0,1]$, which measures how well the geometry of $b_i$ satisfies the spatial constraint implied by cue $k$. The overall GAR score is obtained by aggregating all activated cues:
\begin{equation}
s_{\text{GAR}}(b_i) = \sum_{k \in \mathcal{K}} \delta_k(T)\, f_k(b_i)
\end{equation}

Each scoring function $f_k$ is designed as a simple mapping from geometric descriptors to a normalized plausibility score, reflecting human-interpretable spatial priors. For example, $f_{\text{left}}(b_i)=1-x_i$ assigns higher scores to regions closer to the left image boundary; $f_{\text{center}}(b_i)=1-(|x_i-0.5|+|y_i-0.5|)$ favors centrally located regions; $f_{\text{smaller}}(b_i)=1-a_i$ prefers smaller objects when comparative size is mentioned; and $f_{\text{inside}}(b_i)=(1-|x_i-0.5|)(1-|y_i-0.5|)$ approximates containment by promoting regions closer to the image center. To ensure compatibility with other scoring modules, $s_{\text{GAR}}(b_i)$ is normalized to $[0,1]$ within each candidate set before fusion.


\noindent \textbf{Reliability-aware Fusion.} The three modules provide complementary signals and operate fully independently, enabling a modular and training-free, plug-and-play framework. However, their relative reliability may vary across images and expressions, making naive equal-weight averaging suboptimal. To address this, we propose a reliability-aware fusion scheme that globally weights each module according to its estimated trustworthiness. Let $\mathcal{M}$ denote the set of modules. For each candidate region $b_i$, the final fused score is computed as $F(b_i) = \sum_{m \in \mathcal{M}} \tilde{w}_m \cdot s_m(b_i)$, where $\tilde{w}_m$ is the global fusion weight assigned to module $m$, discussed in section \ref{sec:un}, reflecting its overall reliability. The final prediction selects the proposal with the highest fused score $\hat{b} = \arg\max_{b_i \in \mathcal{B}} F(b_i)$.

\vspace{-8pt}

\subsection{Unsupervised Weight Estimation} \label{sec:un}

To robustly fuse multiple modules without supervision, we propose an unsupervised strategy to estimate their reliability from scored candidate sets. Each module is evaluated based on two complementary cues: \textit{discrimination deviation} and \textit{model independence}.

\noindent \textbf{Discrimination Deviation.} Having obtained the $i$-th sample with a set of candidate boxes $\mathcal{B}_i$, and the corresponding scores $\{{s_m^{(i)}(b_j)} | {b_j \in \mathcal{B}_i}\}$ from module $m$, we define the discrimination deviation of a module as the difference between its maximum and mean prediction scores over candidates in a given sample, as shown by Equation \eqref{eq:4}. A larger discrimination deviation suggests that the module assigns more confident scores, indicating a stronger discriminative capability to identify relevant regions from distractors.
\vspace{-4pt}
\begin{equation}
\mathbf{D}_m^{(i)} = \max_{b_j \in \mathcal{B}_i} s^{(i)}_m(b_j) - \frac{1}{|\mathcal{B}_i|} \sum_{b_j \in \mathcal{B}_i} s_m^{(i)}(b_j)
\label{eq:4}
\end{equation}

\vspace{-4pt}

\noindent \textbf{Model Independence.} To measure how distinct a module’s ranking is from others, we compute the average absolute \emph{Kendall rank correlation} between its scores and those of other modules. Based on a candidate set $\mathcal{B}_i$ and per-module scores $s^{(i)}_m(b)$ for each $b \in \mathcal{B}$, the Kendall rank correlation between modules $m$ and $m'$ is defined as equation \eqref{eq:5}.  We then define the \emph{model independence} of module $m$ on sample $i$ as equation \eqref{eq:independence}. A higher model independence indicates that module $m$ produces rankings less correlated with others, thus offering more complementary signals for robust fusion.
\vspace{-4pt}
\begin{equation}
\begin{gathered}
K^{(i)}(m, m') = \frac{2}{|\mathcal{B}_i|(|\mathcal{B}_i| - 1)}
\sum_{j < k} \mathrm{sign}(s_m^{(i)}(b_j) - s_m^{(i)}(b_k)) \cdot \\
\mathrm{sign}(s_{m'}^{(i)}(b_j) - s_{m'}^{(i)}(b_k))
\end{gathered}
\label{eq:5}
\end{equation}

\vspace{-4pt}
\begin{equation}
\mathbf{I}_m^{(i)} = 1 - \frac{1}{M - 1} \sum_{m' \neq m} |K^{(i)}(m, m')|
\label{eq:independence}
\end{equation}
\vspace{-4pt}

\noindent \textbf{Fusion Weight Computation.} We directly combine the two signals to fusion weights of sample $i$ via softmax function with temperature $\tau$ as equation \eqref{eq:7}. To ensure robustness, we average these weights across all $N$ samples to obtain a global prior weight $\tilde{w}_m = \frac{1}{N} \sum_{i=1}^N w_m^{(i)}$. 

\vspace{-4pt}
\begin{equation}
w^{(i)}_m = \frac{\exp\left( \mathbf{D}^{(i)}(m) \cdot \mathbf{I}^{(i)}(m) / \tau \right)}{\sum_{m'} \exp\left( \mathbf{D}^{(i)}(m') \cdot \mathbf{I}^{(i)}(m') / \tau \right)}
\label{eq:7}
\end{equation}
\vspace{-4pt}

By leveraging both a module's discriminative power and its complementarity with others, our approach produces stable and effective fusion weights, enabling robust multi-module integration.

\begin{table*}[h]
\centering
\small
\begin{tabular}{l|ccc|ccc|cc|c}
\toprule
\textbf{Method} & \multicolumn{3}{c}{\textbf{RefCOCO}} & \multicolumn{3}{c}{\textbf{RefCOCO+}} & \multicolumn{2}{c}{\textbf{RefCOCOg}} & \textbf{Inference Time} \\
\cmidrule(lr){2-4} \cmidrule(lr){5-7} \cmidrule(lr){8-9}  
& \textbf{val} & \textbf{testA} & \textbf{testB} & \textbf{val} & \textbf{testA} & \textbf{testB} & \textbf{val} & \textbf{test} & (s) \\
\midrule
Supervised \textit{w/o VLP} \cite{c:14} & 81.02 & 82.72 & 78.35 & 64.82 & 70.70 & 56.94 & 68.67 & 67.73 & - \\
\midrule 
\textbf{\textit{w/o Object Size Prior}} \\
ReCLIP  \cite{c:02} & 45.78 & 46.10 & 47.07 & 47.87 & 50.10 & 45.10 & 59.33 & 59.01 & 0.67 \\
GDINO$^\dagger$ \cite{c:22}  & 50.58 & 57.08 & 44.99 & 51.48 & 56.95 & 46.29 & 60.56 & 59.68 & 0.09\\
MMGDINO$^\dagger$ \cite{c:12} & 53.30 & 58.71 & 46.73 & 53.37 & 58.94 & 47.6 & 62.72 & 62.65 &0.09 \\
GroundVLP$^\dagger$ \cite{c:04} & 52.46 & 61.46 & 42.89 & 56.18 & \underline{64.73} & 46.78 & 64.09 & 63.41 & 0.67 \\
MCCE-REC \cite{c:34}& 60.78 & 68.99 & 53.33 & \textbf{59.03} & \textbf{67.81} & 48.13 & 62.56 & 62.30 & 1.58  \\
\textbf{Ours \textit{w/ GDINO}} & \underline{69.97} & \underline{72.23} & \underline{67.30} & 56.63  & 60.69 &  \underline{52.81} & \underline{68.40} & \underline{68.23} & 0.63   \\
\textbf{Ours \textit{w/ MMGDINO}} & \textbf{70.38} & \textbf{73.04} & \textbf{68.26} & \underline{57.14} &	61.93 &	\textbf{53.06}  & \textbf{70.65} & \textbf{70.35} & 0.53 \\
\midrule
\textbf{\textit{w/ Object Size Prior}} \\
ReCLIP  \cite{c:02} & 54.04 & 58.60 & 49.54 & 55.07 & 60.47 & 47.41 & 60.85 & 61.85 & 0.67 \\
GDINO$^\dagger$ \cite{c:22}  & 51.62 & 58.32 & 45.12 & 52.74 & 58.73 & 47.15 & 62.83 & 61.98 & 0.09\\
MMGDINO$^\dagger$ \cite{c:12} & 53.96 & 59.86 & 46.91 & 55.03 & 60.97 & 48.35 & 65.38 & 65.29 & 0.09\\
GroundVLP$^\dagger$ \cite{c:04} & 54.39 & 63.43 & 44.44 & 59.43 & \underline{68.16} & 48.66 & 66.83 & 66.33 & 0.69 \\
\textbf{Ours \textit{w/ GDINO}} & \underline{73.76} & \underline{76.44} & \underline{69.44} & \underline{60.36} & 66.66 & \underline{54.51} & \underline{72.39} & \underline{71.33} & 0.59 \\
\textbf{Ours \textit{w/ MMGDINO}} & \textbf{74.46} & \textbf{77.80} & \textbf{70.66} & \textbf{61.86} & \textbf{68.34} & \textbf{54.86} & \textbf{73.22} & \textbf{72.76} &  0.53\\
\bottomrule
\end{tabular}
\caption{Comparative Results on RefCOCO/+/g. The Supervised mothed w/o VLP refers
to TransVG. The best zero-shot accuracy in each column is in \textbf{bold}, and the second best is \underline{underlined}. }
\label{tab:main_results}
 \vspace{-10pt} 
\end{table*}

\vspace{-8pt}
\section{Experiments}
\vspace{-4pt}

\subsection{Experimental Settings}

\noindent \textbf{Dataset and Metrics.} We evaluate our method on RefCOCO, RefCOCO+~\cite{c:10}, and RefCOCOg~\cite{c:11}, three standard REC benchmarks derived from MS COCO~\cite{c:09}. RefCOCO emphasizes relative position, RefCOCO+ suppresses spatial cues to focus on appearance attributes, and RefCOCOg contains longer expressions with complex compositional semantics. Following~\cite{c:02}, we use top-1 accuracy with IoU@0.5 for evaluation.

\noindent \textbf{OSG Setup.} We adopt BLIP-itm-base-coco as the vision-language model and instantiate the detector using two variants of Grounding-DINO, namely Grounding-DINO-Tiny and MM-Grounding-DINO-Tiny in the zero-shot setting. Following ~\cite{c:02}, we generate both cropped and blurred variants for each candidate box to jointly capture localized appearance and contextual cues. All components are used in a frozen and training-free manner, and alternative detectors or VLMs can be seamlessly integrated into our modular pipeline. We apply thresholds $\tau_{\mathrm{box}} = \tau_{\mathrm{text}} = 0.1$ to filter proposals. All evaluations are conducted on a single NVIDIA RTX 4090 GPU.

\vspace{-8pt}
\subsection{Experimental Results and Analysis}

\noindent \textbf{Quantitative Comparison.} The main experimental results are reported in Table~\ref{tab:main_results}. We evaluate our method with both Grounding-DINO and MM-Grounding-DINO as OVDs. With Grounding-DINO, we already surpass strong baselines like ReCLIP and GroundVLP, achieving 73.76\% on RefCOCO val and 71.33\% on RefCOCOg test. Replacing the detector with MM-Grounding-DINO brings further gains, particularly on RefCOCO testB and RefCOCO+ testB. These results demonstrate the effectiveness of our method, and highlight the benefit of combining objectness, semantic, and spatial signals under an unsupervised fusion scheme. Following ReCLIP~\cite{c:02}, we also evaluate under an \textit{Object Size Prior}, filtering out candidates smaller than 5\% of the image. This addresses a common failure mode in OVD, mistaking small, low-relevance regions for the target. As shown in the table, applying this prior leads to consistent and sometimes substantial gains. Despite being fully zero-shot, our method even outperforms some supervised baselines, such as TransVG on RefCOCOg. This comparison further underscores the strength of our fusion-based framework and the potential of leveraging pre-trained modular signals in zero-shot referring expression comprehension. In terms of efficiency, OSG achieves substantially lower inference time than MCCE-REC, which relies on multi-round reasoning with large multimodal language models, making our approach more suitable for practical deployment despite MCCE-REC’s stronger performance on RefCOCO+.

\begin{table}[ht]
  \centering
  \small
  \begin{tabular}{@{} ccc  ccc @{}}
    \toprule
    OVD & VLM & GAR  & \textbf{RefCOCO} & \textbf{RefCOCO+} & \textbf{RefCOCOg} \\
    \midrule
    \ding{51} &        &         & 54.49 & 56.15 & 65.40 \\
              & \ding{51} &       & 53.20 & 57.70 & 63.46 \\
              &        & \ding{51} & 70.86 & 55.90 & 66.52 \\
    \ding{51} & \ding{51} &       & 57.56 & 61.33 & 70.10 \\
    \ding{51} &        & \ding{51} & 72.48 & 56.62 & 69.10 \\
    \ding{51} & \ding{51} & \ding{51} & \textbf{74.46} & \textbf{61.86} & \textbf{73.22} \\
    \bottomrule
  \end{tabular}
  \caption{Ablation study of scoring modules on RefCOCO/+/g validation splits. }
  \label{refcoco}
  \vspace{-5pt}
\end{table}
\footnotetext[1]{$\dagger$ Reproduced under the same zero-shot setting for fair comparison.}
\noindent \textbf{Ablation Study.} To assess the contribution of each scoring module, we conduct an ablation study on the validation splits of RefCOCO/+/g in Table~\ref{refcoco}. The objectness score from OVD provides a reasonable baseline, while the vision-language matching score captures high-level semantics. Notably, GAR alone already yields strong performance, especially on RefCOCO and RefCOCOg, where referring expressions frequently involve relative position, size, or containment. This suggests that explicit geometric reasoning is particularly effective when spatial cues are present in the language. Combining modules consistently improves performance across datasets. Adding GAR to OVD results in a substantial gain on RefCOCO and RefCOCOg, indicating that geometry complements objectness by suppressing spatially inconsistent proposals. In contrast, the improvement brought by GAR on RefCOCO+ is more modest, which aligns with the dataset design where explicit spatial expressions are largely suppressed. When all three modules are integrated, the full system achieves the best results on all benchmarks, confirming the complementary roles of objectness, semantics, and geometry in zero-shot visual grounding.

\begin{table}[htbp]
\centering
 \small

\begin{tabular}{cccc}
\toprule
\textbf{Method} & \textbf{RefCOCO} & \textbf{RefCOCO+} & \textbf{RefCOCOg} \\
\midrule
Equal Weighting & 73.86 & 61.17 & 72.60 \\
\midrule
$\mathbf{D}$  &  74.15 & 61.81 & 73.10 \\
$\mathbf{I}$ & 74.37  & 60.88 & 71.92  \\
$\mathbf{D}$ * $\mathbf{I}$ &  \textbf{74.46} & \textbf{61.86} &  \textbf{73.22} \\
\bottomrule
\end{tabular}
\caption{Ablation Study of the weight estimation strategy on RefCOCO/+/g validation splits.}
\label{ablation-weight-strategy}
\vspace{-15pt}
\end{table}


To evaluate our unsupervised weighting strategy, we compare several variants in Table~\ref{ablation-weight-strategy}. While the Equal Weighting baseline already performs strongly due to the high quality of individual modules, incorporating $\mathbf{D}$ or $\mathbf{I}$ individually brings marginal improvements. Notably, combining both via multiplication consistently achieves the best performance, confirming their complementary roles and validating our strategy as a principled, training-free solution for reliability-aware fusion.
\vspace{-4pt}
\section{Conclusion}
\vspace{-4pt}
We present OSG, a simple yet effective framework for zero-shot referring expression comprehension, which integrates open-vocabulary detection, semantic alignment, and geometry-aware reasoning without task-specific training. To enable robust fusion, we introduce an unsupervised weighting strategy based on discrimination deviation and model independence. Experiments on RefCOCO/+/g demonstrate strong zero-shot performance, validating that robust and accurate grounding can emerge from the coordinated fusion of objectness, semantics, and geometry.
\vspace{-4pt}
\section*{Acknowledgment}
\vspace{-4pt}
This work is jointly supported by the Fundamental Research Funds for the Central Universities (D5000250044, D5000250060), Natural Science Basic Research Program of Shaanxi (2025JC-YBQN-882, 2025JC-YBQN-805), National Natural Science Foundation of China (62302093, 62506301), Jiangsu Province Natural Science Fund (BK20230833), and Big Data Computing Center of Southeast University.

\vfill\pagebreak

\bibliographystyle{IEEEbib}
\bibliography{strings,refs}

@inproceedings{c:01,
  author    = {Han, Zeyu and Zhu, Fangrui and Lao, Qianru and Jiang, Huaizu},
  booktitle = {2024 IEEE/CVF Conference on Computer Vision and Pattern Recognition (CVPR)},
  title     = {Zero-Shot Referring Expression Comprehension via Structural Similarity Between Images and Captions},
  year      = {2024},
  volume    = {},
  number    = {},
  pages     = {14364-14375},
  doi       = {10.1109/CVPR52733.2024.01362}
}

@inproceedings{c:02,
  title     = {{R}e{CLIP}: A Strong Zero-Shot Baseline for Referring Expression Comprehension},
  author    = {Subramanian, Sanjay  and
               Merrill, William  and
               Darrell, Trevor  and
               Gardner, Matt  and
               Singh, Sameer  and
               Rohrbach, Anna},
  editor    = {Muresan, Smaranda  and
               Nakov, Preslav  and
               Villavicencio, Aline},
  booktitle = {Proceedings of the 60th Annual Meeting of the Association for Computational Linguistics (Volume 1: Long Papers)},
  month     = may,
  year      = {2022},
  address   = {Dublin, Ireland},
  publisher = {Association for Computational Linguistics},
  url       = {https://aclanthology.org/2022.acl-long.357/},
  doi       = {10.18653/v1/2022.acl-long.357},
  pages     = {5198--5215}
}

@inproceedings{c:03,
  title     = {Learning Transferable Visual Models From Natural Language Supervision},
  author    = {Alec Radford and Jong Wook Kim and Chris Hallacy and Aditya Ramesh and Gabriel Goh and Sandhini Agarwal and Girish Sastry and Amanda Askell and Pamela Mishkin and Jack Clark and Gretchen Krueger and Ilya Sutskever},
  booktitle = {International Conference on Machine Learning},
  year      = {2021},
  url       = {https://api.semanticscholar.org/CorpusID:231591445}
}

@article{c:04,
  author  = {Shen, Haozhan and Zhao, Tiancheng and Zhu, Mingwei and Yin, Jianwei},
  year    = {2024},
  month   = {03},
  pages   = {4766-4775},
  title   = {GroundVLP: Harnessing Zero-Shot Visual Grounding from Vision-Language Pre-training and Open-Vocabulary Object Detection},
  volume  = {38},
  journal = {Proceedings of the AAAI Conference on Artificial Intelligence},
  doi     = {10.1609/aaai.v38i5.28278}
}

@InProceedings{c:09,
author="Lin, Tsung-Yi
and Maire, Michael
and Belongie, Serge
and Hays, James
and Perona, Pietro
and Ramanan, Deva
and Doll{\'a}r, Piotr
and Zitnick, C. Lawrence",
editor="Fleet, David
and Pajdla, Tomas
and Schiele, Bernt
and Tuytelaars, Tinne",
title="Microsoft COCO: Common Objects in Context",
booktitle="Computer Vision -- ECCV 2014",
year="2014",
publisher="Springer International Publishing",
address="Cham",
pages="740--755",
isbn="978-3-319-10602-1"
}

@INPROCEEDINGS{c:10,
  author={Mao, Junhua and Huang, Jonathan and Toshev, Alexander and Camburu, Oana and Yuille, Alan and Murphy, Kevin},
  booktitle={2016 IEEE Conference on Computer Vision and Pattern Recognition (CVPR)}, 
  title={Generation and Comprehension of Unambiguous Object Descriptions}, 
  year={2016},
  volume={},
  number={},
  pages={11-20},
  doi={10.1109/CVPR.2016.9}}

@InProceedings{c:11,
author="Yu, Licheng
and Poirson, Patrick
and Yang, Shan
and Berg, Alexander C.
and Berg, Tamara L.",
editor="Leibe, Bastian
and Matas, Jiri
and Sebe, Nicu
and Welling, Max",
title="Modeling Context in Referring Expressions",
booktitle="Computer Vision -- ECCV 2016",
year="2016",
publisher="Springer International Publishing",
address="Cham",
pages="69--85",
isbn="978-3-319-46475-6"
}

@misc{c:12,
      title={An Open and Comprehensive Pipeline for Unified Object Grounding and Detection}, 
      author={Xiangyu Zhao and Yicheng Chen and Shilin Xu and Xiangtai Li and Xinjiang Wang and Yining Li and Haian Huang},
      year={2024},
      eprint={2401.02361},
      archivePrefix={arXiv},
      primaryClass={cs.CV},
      url={https://arxiv.org/abs/2401.02361}, 
}

@inproceedings{c:13,
  title={BLIP: Bootstrapping Language-Image Pre-training for Unified Vision-Language Understanding and Generation},
  author={Junnan Li and Dongxu Li and Caiming Xiong and Steven C. H. Hoi},
  booktitle={International Conference on Machine Learning},
  year={2022},
  url={https://api.semanticscholar.org/CorpusID:246411402}
}

@inproceedings{c:14,
title = {TransVG: End-to-End Visual Grounding with Transformers},
author = {Deng, Jiajun and Yang, Zhengyuan and Chen, Tianlang and Zhou, Wengang and Li, Houqiang},
year = {2021},
month = {10},
pages = {1749-1759},
doi = {10.1109/ICCV48922.2021.00179}
}

@INPROCEEDINGS {c:17,
author = { Yu, Licheng and Lin, Zhe and Shen, Xiaohui and Yang, Jimei and Lu, Xin and Bansal, Mohit and Berg, Tamara L. },
booktitle = { 2018 IEEE/CVF Conference on Computer Vision and Pattern Recognition (CVPR) },
title = {{ MAttNet: Modular Attention Network for Referring Expression Comprehension }},
year = {2018},
volume = {},
ISSN = {},
pages = {1307-1315},
doi = {10.1109/CVPR.2018.00142},
url = {https://doi.ieeecomputersociety.org/10.1109/CVPR.2018.00142},
publisher = {IEEE Computer Society},
address = {Los Alamitos, CA, USA},
month =Jun}

@INPROCEEDINGS{c:18,
  author={Yang, Sibei and Li, Guanbin and Yu, Yizhou},
  booktitle={2019 IEEE/CVF International Conference on Computer Vision (ICCV)}, 
  title={Dynamic Graph Attention for Referring Expression Comprehension}, 
  year={2019},
  volume={},
  number={},
  pages={4643-4652},
  doi={10.1109/ICCV.2019.00474}}

@article{c:19,
  title={TransVG: End-to-End Visual Grounding with Transformers},
  author={Jiajun Deng and Zhengyuan Yang and Tianlang Chen and Wen-gang Zhou and Houqiang Li},
  journal={2021 IEEE/CVF International Conference on Computer Vision (ICCV)},
  year={2021},
  pages={1749-1759},
  url={https://api.semanticscholar.org/CorpusID:233296838}
}

@article{c:20,
author = {Deng, Jiajun and Yang, Zhengyuan and Liu, Daqing and Chen, Tianlang and Zhou, Wengang and Zhang, Yanyong and Li, Houqiang and Ouyang, Wanli},
title = {TransVG++: End-to-End Visual Grounding With Language Conditioned Vision Transformer},
year = {2023},
issue_date = {Nov. 2023},
publisher = {IEEE Computer Society},
address = {USA},
volume = {45},
number = {11},
issn = {0162-8828},
url = {https://doi.org/10.1109/TPAMI.2023.3296823},
doi = {10.1109/TPAMI.2023.3296823},
journal = {IEEE Trans. Pattern Anal. Mach. Intell.},
month = nov,
pages = {13636–13652},
numpages = {17}
}

@INPROCEEDINGS{c:21,
  author={Liao, Yue and Liu, Si and Li, Guanbin and Wang, Fei and Chen, Yanjie and Qian, Chen and Li, Bo},
  booktitle={2020 IEEE/CVF Conference on Computer Vision and Pattern Recognition (CVPR)}, 
  title={A Real-Time Cross-Modality Correlation Filtering Method for Referring Expression Comprehension}, 
  year={2020},
  volume={},
  number={},
  pages={10877-10886},
  doi={10.1109/CVPR42600.2020.01089}}

@inproceedings{c:22,
author = {Liu, Shilong and Zeng, Zhaoyang and Ren, Tianhe and Li, Feng and Zhang, Hao and Yang, Jie and Jiang, Qing and Li, Chunyuan and Yang, Jianwei and Su, Hang and Zhu, Jun and Zhang, Lei},
title = {Grounding DINO: Marrying DINO with Grounded Pre-training for Open-Set Object Detection},
year = {2024},
isbn = {978-3-031-72969-0},
publisher = {Springer-Verlag},
address = {Berlin, Heidelberg},
url = {https://doi.org/10.1007/978-3-031-72970-6_3},
doi = {10.1007/978-3-031-72970-6_3},
booktitle = {Computer Vision – ECCV 2024: 18th European Conference, Milan, Italy, September 29–October 4, 2024, Proceedings, Part XLVII},
pages = {38–55},
numpages = {18},
location = {Milan, Italy}
}

@INPROCEEDINGS{c:23,
  author={Li, Liunian Harold and Zhang, Pengchuan and Zhang, Haotian and Yang, Jianwei and Li, Chunyuan and Zhong, Yiwu and Wang, Lijuan and Yuan, Lu and Zhang, Lei and Hwang, Jenq-Neng and Chang, Kai-Wei and Gao, Jianfeng},
  booktitle={2022 IEEE/CVF Conference on Computer Vision and Pattern Recognition (CVPR)}, 
  title={Grounded Language-Image Pre-training}, 
  year={2022},
  volume={},
  number={},
  pages={10955-10965},
  doi={10.1109/CVPR52688.2022.01069}}

@inproceedings{c:24,
  title={Open-vocabulary Object Detection via Vision and Language Knowledge Distillation},
  author={Xiuye Gu and Tsung-Yi Lin and Weicheng Kuo and Yin Cui},
  booktitle={International Conference on Learning Representations},
  year={2021},
  url={https://api.semanticscholar.org/CorpusID:238744187}
}

@INPROCEEDINGS{c:25,
  author={Kamath, Aishwarya and Singh, Mannat and LeCun, Yann and Synnaeve, Gabriel and Misra, Ishan and Carion, Nicolas},
  booktitle={2021 IEEE/CVF International Conference on Computer Vision (ICCV)}, 
  title={MDETR - Modulated Detection for End-to-End Multi-Modal Understanding}, 
  year={2021},
  volume={},
  number={},
  pages={1760-1770},
  doi={10.1109/ICCV48922.2021.00180}}

@inproceedings{c:26,
  author       = {Weijie Su and
                  Xizhou Zhu and
                  Yue Cao and
                  Bin Li and
                  Lewei Lu and
                  Furu Wei and
                  Jifeng Dai},
  title        = {{VL-BERT:} Pre-training of Generic Visual-Linguistic Representations},
  booktitle    = {8th International Conference on Learning Representations, {ICLR} 2020,
                  Addis Ababa, Ethiopia, April 26-30, 2020},
  publisher    = {OpenReview.net},
  year         = {2020},
  url          = {https://openreview.net/forum?id=SygXPaEYvH},
  bibsource    = {dblp computer science bibliography, https://dblp.org}
}

@InProceedings{c:27,
author="Chen, Yen-Chun
and Li, Linjie
and Yu, Licheng
and El Kholy, Ahmed
and Ahmed, Faisal
and Gan, Zhe
and Cheng, Yu
and Liu, Jingjing",
editor="Vedaldi, Andrea
and Bischof, Horst
and Brox, Thomas
and Frahm, Jan-Michael",
title="UNITER: UNiversal Image-TExt Representation Learning",
booktitle="Computer Vision -- ECCV 2020",
year="2020",
publisher="Springer International Publishing",
address="Cham",
pages="104--120",
isbn="978-3-030-58577-8"
}

@ARTICLE{c:34,
  author={Qiu, Heqian and Wang, Lanxiao and Zhao, Taijin and Meng, Fanman and Wu, Qingbo and Li, Hongliang},
  journal={IEEE Transactions on Circuits and Systems for Video Technology}, 
  title={MCCE-REC: MLLM-Driven Cross-Modal Contrastive Entropy Model for Zero-Shot Referring Expression Comprehension}, 
  year={2025},
  volume={35},
  number={1},
  pages={754-768},
  doi={10.1109/TCSVT.2024.3462100}}

\end{document}